\pdfoutput=1
\documentclass[10pt,twocolumn,letterpaper]{article}
\usepackage[pagenumbers]{cvpr}
\makeatletter
\@ifundefined{nolinenumbers}{\newenvironment{nolinenumbers}{}{}}{}
\makeatother
\usepackage{graphicx}
\usepackage{amsmath,amssymb}
\usepackage{booktabs}
\usepackage{multirow}
\usepackage{array}
\usepackage{colortbl}
\definecolor{focalgreen}{HTML}{E7F3E8}
\usepackage{xspace}
\usepackage{microtype}
\newcommand{\tablehead}[1]{\(\vcenter{\hbox{\shortstack{#1}}}\)}
\newcommand{\method}{FocalRoute\xspace}
\newcommand{\ourmethod}{\textbf{FocalRoute (Ours)}}
\newcommand{\Nsel}{N_{\mathrm{sel}}}
\newcommand{\Nagg}{N_{\mathrm{agg}}}
\newcommand{\Nvis}{N_{\mathrm{vis}}}
\newcommand{\Nin}{N_{\mathrm{in}}}
\newcommand{\stopgrad}{\operatorname{sg}}
\newcommand{\softmax}{\operatorname{softmax}}
\newcommand{\TopK}{\operatorname{TopK}}
\newcommand{\LN}{\operatorname{LN}}
\newcommand{\SiLU}{\operatorname{SiLU}}
\newcommand{\flow}{\mathcal{L}_{\mathrm{flow}}}
\newcommand{\hardloss}{\mathcal{L}_{\mathrm{sel}}}

\definecolor{cvprblue}{rgb}{0.21,0.49,0.74}
\usepackage[breaklinks,colorlinks,allcolors=cvprblue]{hyperref}

\newcommand{\PlusRSixtyFourScore}{78.65}
\newcommand{\PlusROneTwentyEightScore}{82.12}
\newcommand{\PlusVLAACLScore}{81.81}
\newcommand{\PlusVLAACLKThirtyTwoScore}{76.26}

\newcommand{\InferenceDenseLatency}{27.39}
\newcommand{\InferenceRSixtyFourLatency}{15.57}
\newcommand{\InferenceROneTwentyEightLatency}{16.76}
\newcommand{\InferenceRSixtyFourSpeedup}{1.76}
\newcommand{\InferenceROneTwentyEightSpeedup}{1.63}

\title{FocalRoute: Where to Focus, What to Preserve\\
for Visual Token Compression in Vision--Language--Action Models}
\author{Shenli Zheng$^{1}$ \quad Yu Zhong$^{2}$ \quad Jiacheng Yang$^{3}$ \quad Rongyu Zhang$^{1}$ \quad Zhou Fang$^{1}$ \quad Enyu Li$^{2}$\\
Peiwen Lin$^{2}$ \quad Chuang Wang$^{2}$ \quad Yuan Du$^{1}$ \quad Yijiang Liu$^{3}$ \quad Li Du$^{1}$\\[0.4em]
{\normalsize $^{1}$Nanjing University \quad $^{2}$AGIBOT \quad $^{3}$Nanjing University of Information Science and Technology}\\[0.25em]
{\small Code: \url{https://github.com/leoboynju/focalroute}}}
\begin{document}
\maketitle
\raggedbottom
\suppressfloats[t]
\begin{figure}[t]
\centering
\includegraphics[width=\columnwidth]{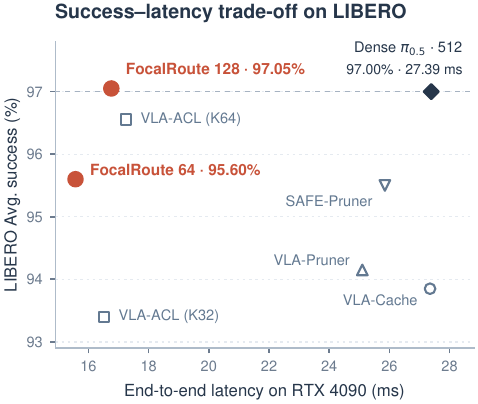}
\caption{\textbf{Better accuracy--latency trade-offs on LIBERO.}
At matched compression levels, FocalRoute achieves higher success rates
and lower latency than other VLA token compression methods. With a budget of 128 visual
tokens, its LIBERO success rate is on par with the original $\pi_{0.5}$ policy.}
\label{fig:teaser}
\end{figure}
\begin{abstract}
Robotic manipulation requires precise visual detail and broader scene context,
yet their relevance shifts across camera views as a task unfolds.
Vision--language--action (VLA) models typically pass dense visual tokens from
every view to the policy backbone at each planning step, incurring computation
for both task-relevant evidence and redundant regions. We present FocalRoute,
a task-conditioned visual routing framework that balances explicit detail
with compressed context. A Visual Token Selector branch jointly selects task-relevant
visual tokens across views, while a Visual Token Aggregator branch combines all valid visual tokens into a small
set of aggregated tokens, retaining a path to information beyond the selected
regions. At each planning step, FocalRoute reallocates a fixed visual budget
across views based on the current observation and instruction.
Offline semantic annotations calibrate the selection budget and supervise the
Selector, while the Aggregator learns from action prediction.
With 64 and 128 visual tokens, FocalRoute-equipped $\pi_{0.5}$ achieves
95.60\% and 97.05\% success on LIBERO, respectively.
On an NVIDIA RTX 4090, their measured end-to-end inference latencies are
\InferenceRSixtyFourLatency\ and \InferenceROneTwentyEightLatency\,ms,
compared with \InferenceDenseLatency\,ms for the uncompressed
512-visual-token policy, yielding $\InferenceRSixtyFourSpeedup\times$
and $\InferenceROneTwentyEightSpeedup\times$ speedups, respectively.
\end{abstract}

\section{Introduction}
\label{sec:intro}
Consider placing an object in a basket. Before grasping, a scene camera reveals
the object--goal relationship; during contact, a wrist camera exposes
the gripper and object boundary. After the grasp, the robot must relate the
held object to its goal again. The instruction remains unchanged,
but the visual evidence needed to act shifts across regions and views.
An efficient policy should allocate its visual budget accordingly.

Vision--language--action (VLA) models encode camera images into dense visual
tokens, which are then processed by an LLM backbone~\cite{openvla,pi0,pi05}.
With multiple camera views, these long visual sequences increase the LLM's
inference cost. Compressing the tokens between the vision encoder and the
LLM directly reduces this sequence-processing cost.
Yet selecting only a few tokens risks omitting
context, while aggregating everything can blur fine manipulation detail.
The central question is: \emph{what should remain explicit, and what can be
compressed into context under a limited visual budget?}

Answering this question requires a useful signal for where to focus.
Attention scores from a VLA's vision encoder or language backbone are
convenient importance heuristics, but need not identify the visual evidence
required for the current action~\cite{attentionexplanation,ties}. ViT attention
can concentrate on high-norm tokens in low-information regions~\cite{registers},
while positional bias and attention sinks in VLM language backbones can inflate
scores for irrelevant or padding tokens~\cite{attentiondebias}.
Visual sinks have also been observed in SigLIP-based models~\cite{diysink},
and SigLIP2 exhibits localized high-norm outliers~\cite{tamingoutliers}.
Such tokens can encode global context rather than local spatial
detail~\cite{diysink}, so a high attention score alone does not establish
action relevance. We therefore use task semantics as a spatial prior.
We propose \method, a unified framework comprising an offline,
task-conditioned token-annotation pipeline, a \textbf{Visual Token Selector
branch} that preserves task-relevant detail, and a \textbf{Visual Token
Aggregator branch} that compresses broader visual context.

To obtain task-relevant token supervision, we develop an offline annotation
pipeline combining sparse semantic grounding with image segmentation.
We localize the object, goal, gripper, and arm in sampled frames using
Qwen3-VL-8B~\cite{qwen3vl}, then use SAM ViT-H~\cite{sam} to segment these regions
independently in each view. From the resulting masks, we derive token-level
supervision and calibrate the selection budget according to retained
annotation mass, without invoking a language model on every frame.

Using this supervision, we design the Visual Token Selector branch to allocate
the calibrated selection budget jointly across camera views. Conditioning selection
on the current observation and instruction allows the number of retained tokens
from each camera to change as the task progresses, accommodating shifts between
scene-level spatial relationships and wrist-view interaction details. We apply
semantic supervision to labeled samples and retain the action objective
throughout training.

To retain information beyond the selected tokens, we introduce the Visual Token
Aggregator branch. We learn instruction-conditioned weighted combinations of
all valid visual tokens through the action objective, yielding a compact
representation of broader scene context. Combining selected and aggregated
tokens shortens the policy's visual prefix. Figure~\ref{fig:teaser} summarizes
the resulting accuracy--latency trade-off.

\begin{samepage}
Our contributions are threefold:
\begin{itemize}
\item \textbf{Task-conditioned token annotation.}
We develop an offline annotation pipeline that converts sparse task grounding
into spatial masks for token supervision and selection-budget calibration.
\item \textbf{Cross-view visual token selection.}
We design the Visual Token Selector branch for semantically guided,
task-dependent token allocation across camera views under a fixed budget.
\item \textbf{Instruction-conditioned visual token aggregation.}
We introduce the Visual Token Aggregator branch to retain a compact,
instruction-conditioned representation of broader visual information alongside
the selected tokens.
\end{itemize}
\end{samepage}

\begin{figure*}[t]
\centering
\includegraphics[width=\textwidth]{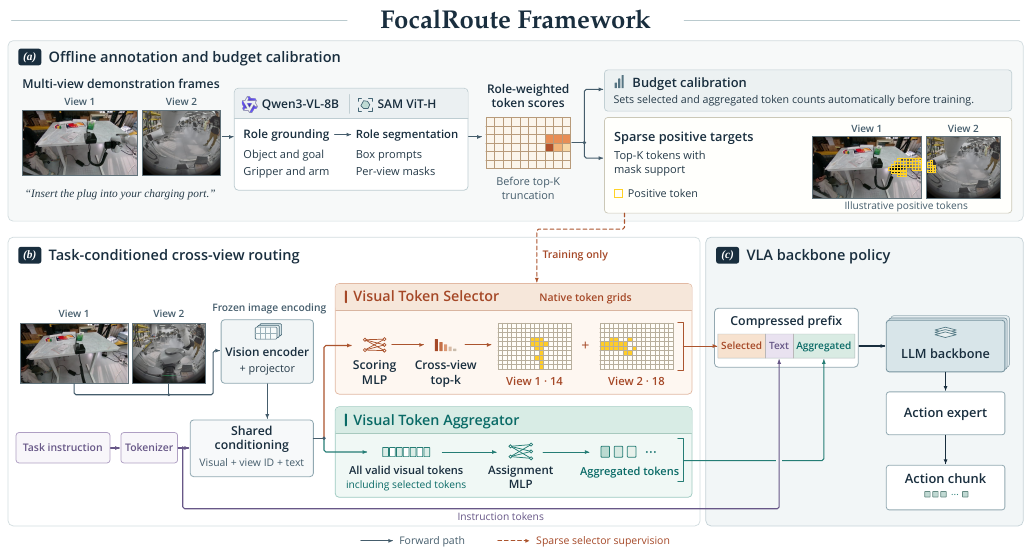}
\caption{\textbf{FocalRoute: offline annotation and joint cross-view policy training.}
\textbf{(a)} Qwen3-VL-8B and SAM ViT-H provide sparse token supervision;
offline budget determination combines annotation-based selection calibration
with an input-size-based aggregation rule.
\textbf{(b)} Cross-view selection and aggregation are jointly trained with
the policy using action loss and sparse selector supervision.
\textbf{(c)} The compressed prefix is fed into the VLA backbone for action
prediction, enabling integration with different mainstream VLA architectures.}
\label{fig:overview}
\end{figure*}
\section{Related Work}
\label{sec:related}
\paragraph{Vision-Language-Action Models.}
OpenVLA grounds robot actions in images and instructions~\cite{openvla};
OpenVLA-OFT improves efficiency through parallel action-chunk decoding~\cite{oft}.
$\pi_0$ and $\pi_{0.5}$ use flow-based action experts~\cite{pi0,pi05}, while
GR00T N1 couples vision--language reasoning with diffusion-based
control~\cite{gr00tn1}. InternVLA-A1.5 integrates latent foresight with
language understanding for compositional generalization~\cite{internvla15},
while LingBot-VLA 2.0 scales cross-embodiment pretraining for whole-body
control~\cite{lingbotvla2}.

\paragraph{Visual Token Compression for VLA Models.}
Visual compression reduces the sequence processed by the policy backbone
through token selection, merging, or aggregation. DynamicViT learns sparse
selection~\cite{dynamicvit}, FastV uses attention-based pruning~\cite{fastv},
and ToMe merges similar tokens~\cite{tome}. TokenLearner learns compact
aggregates~\cite{tokenlearner}, while VisionZip combines dominant tokens with
compressed contextual features~\cite{visionzip}.

For VLA policies, token relevance also varies across network layers and
control steps. Training-free methods exploit these internal and temporal
signals: VLA-Pruner combines semantic saliency with smoothed action
relevance~\cite{vlapruner}, and SAFE-Pruner supplements shallow attention with
deep-layer saliency transferred from previous full-context key
timesteps~\cite{safepruner}. VLA-Cache reuses KV for minimally changed tokens
while recomputing task-relevant ones~\cite{vlacache}. SQAP-VLA jointly designs
quantization and pruning to accommodate low-bit attention
distortion~\cite{sqapvla}.

Learned compression takes several forms. LightVLA generates token-selection
queries from visual--language cross-attention and uses Gumbel--softmax to
train discrete token choices jointly with the policy, retaining the selected
tokens' original position IDs~\cite{lightvla}. GridS instead predicts
task-driven continuous sampling coordinates and interpolates their features
from the four neighboring grid locations, allowing both sampling positions
and policy parameters to be optimized end to end~\cite{grids}.
VLA-ACL keeps the policy frozen and trains a scorer through action consistency
with full-context predictions, retaining a fixed number of tokens per
view~\cite{vlaacl}. BFA++ uses offline token- and camera-level labels to learn
hierarchical multi-view pruning~\cite{bfa}. Beyond pruning, Compressor-VLA
reconstructs instruction-guided semantic and spatial tokens through two
compression pathways~\cite{compressorvla}. ThinkProprio combines language-
and proprioception-guided selection with a single global context token
obtained by projecting the mean visual feature~\cite{thinkproprio}.

FocalRoute uses sparse task-conditioned annotations both to supervise token
selection and to calibrate its budget before training. A single
instruction-conditioned Selector shares this budget across views, allowing
their token counts to change during manipulation without camera-level labels
or fixed per-view quotas. Selected tokens are preserved alongside
multiple instruction-conditioned aggregated tokens, retaining explicit
visual detail and a compact representation of scene context. The router and
language/action backend are jointly adapted using token supervision and the
action objective.

\section{Method}
\label{sec:method}
FocalRoute combines offline semantic annotation with instruction-conditioned
cross-view routing to compress visual inputs before the VLA backbone
(Fig.~\ref{fig:overview}). The Visual Token Selector (Selector) preserves
individual visual tokens, while the Visual Token Aggregator (Aggregator)
represents broader context through learned mixtures. Annotation-based selection
calibration and an input-size-based aggregation rule determine the fixed budget
$\Nvis=\Nsel+\Nagg$; joint policy training aligns both branches with action
prediction, allowing their contents and cross-view allocation to adapt to
each observation.

\subsection{Task-conditioned token annotation}
\label{sec:labels}
We ground four semantic roles---object, goal, gripper, and arm---in sparsely
sampled demonstration frames using Qwen3-VL-8B~\cite{qwen3vl}, then segment
the proposed regions independently in each view with SAM ViT-H~\cite{sam}.
The resulting spatial pseudo-labels provide a task-conditioned prior for
selection supervision and dataset-level selection-budget calibration.

\begin{figure*}[t]
\centering
\includegraphics[width=\textwidth]{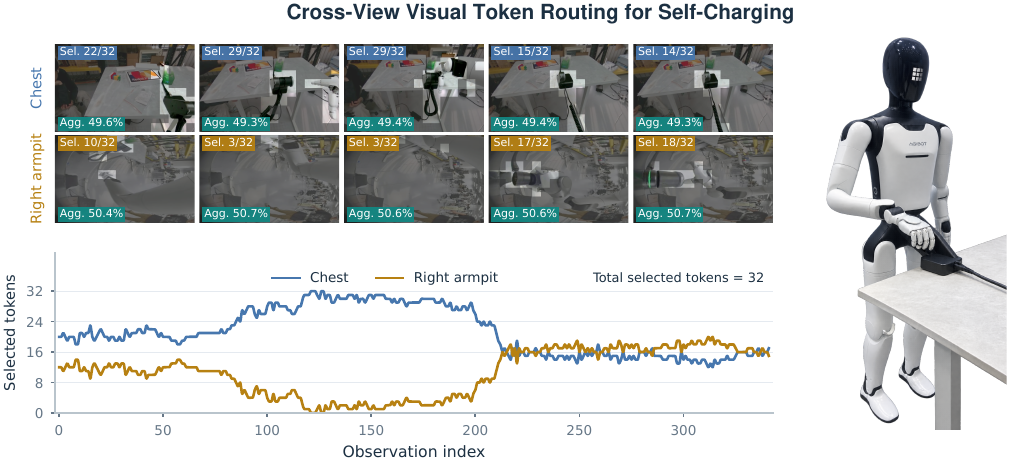}
\caption{\textbf{Dynamic selection with broad cross-view aggregation.}
During AGIBOT A3 Ultra self-charging, selected-token allocation shifts
between cameras while aggregation draws almost equally from both.
GR00T N1.6 + FocalRoute uses 32 selected and 32 aggregated tokens.
Five recorded observations align with curves interpolating all 342
selection counts; selected regions retain color and others are dimmed.
Sel. denotes per-view selections; Agg. denotes aggregation source-weight
share. The recorded sequence illustrates routing behavior,
with closed-loop success reported in Table~\ref{tab:a3-charging}.}
\label{fig:routing}
\end{figure*}

\paragraph{Role-normalized semantic scores.}
Let $M_r^{(c)}(p)$ be the confidence-weighted mask for role $r$ at pixel $p$
in view $c$, aligned with the policy input. Normalizing each role jointly
across views prevents large regions from dominating by area; pooling the
weighted relevance then gives token scores:
\begin{equation}
 \begin{aligned}
 u^{(c)}(p)&=\sum_r w_r
 \frac{M_r^{(c)}(p)}{\max(\delta,\sum_{c',p'}M_r^{(c')}(p'))},\\
 \alpha_i&=\frac{1}{|\Omega_i|}\sum_{p\in\Omega_i}u^{(c(i))}(p),
 \end{aligned}
 \label{eq:annotation}
\end{equation}
Here $w_r$ weights each role, $\delta>0$ stabilizes normalization, and
$\Omega_i$ covers token $i$ in view $c(i)$.
Let $\mathcal F$ contain tokens with sufficient object, goal, or gripper
mask coverage. The positive set $\mathcal P_K=\TopK_{i\in\mathcal F}(\alpha_i)$
contains at most $K$ supported tokens; other regions are not explicitly
labeled as background. Role weights and thresholds are in the supplement.

\paragraph{Selection-budget calibration.}
\label{sec:budget}
Selection capacity is determined by retained semantic score mass. For
observation $t$, let $\mathcal T_n^{(t)}$ contain the highest-scoring
$\min(n,|\mathcal F_t|)$ supported tokens. Their retained fraction and
dataset mean are
\begin{equation}
 C_t(n)=\frac{\sum_{i\in\mathcal T_n^{(t)}}\alpha_{t,i}}
                   {\sum_{i\in\mathcal U_t}\alpha_{t,i}},\qquad
 \bar C(n)=\frac{1}{|\mathcal D_+|}\sum_{t\in\mathcal D_+} C_t(n),
 \label{eq:coverage}
\end{equation}
where $\mathcal U_t$ includes all eligible scored positions after annotation
filtering, including sub-threshold boundary tokens, and $\mathcal D_+$ contains
observations with nonempty support. Scores precede the supervision cap $K$,
so calibration is independent of that cap. For mean retention $\rho$ and
alignment unit $a$, we choose
\begin{equation}
 \Nsel=\min_{n\in\{a,2a,\ldots\}}\{n:\bar C(n)\geq\rho\}.
 \label{eq:budget}
\end{equation}
This criterion measures annotation-based capacity, rather than learned
selection accuracy or a per-observation retention guarantee.

\subsection{Cross-view visual token selection}
\label{sec:router}
\label{sec:features}
To allocate detail across views, we combine each projected visual feature
$x_i\in\mathbb R^D$ with a learned camera embedding, $v_i=x_i+e_{c(i)}$,
and summarize the backbone's instruction-token embeddings by their masked
mean $q$. For $\pi_{0.5}$, visual features come from SigLIP and its
projector~\cite{siglip,paligemma}. Both branches share the representation
\begin{equation}
 f_i=\SiLU\!\left(W_x\LN_v(v_i)+W_q\LN_q(q)\right),
 \label{eq:joint}
\end{equation}
where $W_x$ and $W_q$ are learned affine projections and the two layer
normalizations act on visual and instruction features separately.

\paragraph{Selection across views.}
A two-layer scoring MLP with SiLU activation maps $f_i$ to $s_i$, and the Top-$\Nsel$ positions are selected
jointly from the valid visual-token set $\mathcal V$. Thus
$\sum_c N_{\mathrm{sel},t}^{(c)}=\Nsel$ without imposing a fixed per-view quota.
Selected features retain their source order; during training, a relaxed-sorting
straight-through estimator~\cite{neuralsort} makes the discrete choice trainable:
\begin{equation}
 P^{\rm ST}=P^{\rm hard}+\widetilde P-\stopgrad(\widetilde P),
 \qquad Z_{\mathrm{sel}}=P^{\rm ST}V.
 \label{eq:st}
\end{equation}
Here $V$ stacks $v_i$, while $P^{\rm hard}$ and $\widetilde P$ share the
same source-ordered rows. Forward values remain exact, with surrogate
gradients through the relaxation; inference uses discrete selection.

\subsection{\texorpdfstring{Instruction-conditioned\\visual token aggregation}{Instruction-conditioned visual token aggregation}}
\label{sec:aggregation}
To preserve context beyond individual selected features, the Aggregator
predicts instruction-conditioned mixtures over all valid visual tokens.
A two-layer assignment MLP with SiLU activation maps $f_i$ to logits $a_{ig}$
for aggregation slot $g$:
\begin{equation}
 A_{ig}=\frac{\exp(a_{ig})}{\sum_{j\in\mathcal V}\exp(a_{jg})},
 \qquad z_g=\sum_{i\in\mathcal V}A_{ig}v_i.
 \label{eq:global}
\end{equation}
Each slot normalizes over source tokens, including those retained by the
Selector. Thus $Z_{\mathrm{agg}}=[z_1,\ldots,z_{\Nagg}]$ complements selected
detail with cross-view context, without predefined semantic roles per slot.

For $\Nin=|\mathcal V|$ valid input tokens and compression factor $\kappa$,
we set $\Nagg=a\lceil\Nin/(\kappa a)\rceil$. This input-size-based rule
complements annotation-based selection calibration; both capacities are
fixed before training, whereas their token contents depend on the observation.

\subsection{Policy integration and joint training}
For $\pi_{0.5}$, the compressed prefix is
$[Z_{\mathrm{sel}};E;Z_{\mathrm{agg}}]$, where $E$ contains instruction-token
embeddings. Selected, instruction, and action tokens retain their original
rotary positions~\cite{rope,vlaacl}, preserving their positional relationships;
aggregated tokens lack unique source coordinates and receive new positions
after the original action range. With $T$ valid instruction tokens and action
horizon $L$, the zero-based IDs are
\begin{equation}
 \begin{aligned}
 p^{\mathrm{sel}}_h&=p_{j_h}, & p^E_j&=\Nin+j,\\
 p^{\mathrm{act}}_\ell&=\Nin+T+\ell, & p^{\mathrm{agg}}_g&=\Nin+T+L+g.
 \end{aligned}
 \label{eq:positions}
\end{equation}
Here $p_{j_h}$ is the original position of selected token $h$. The language
backbone processes the compact prefix once per planning step, and its
layer-wise KV conditions the action expert throughout denoising.

\paragraph{Joint training.}
We initialize from the pretrained policy and jointly optimize the router
and full language/action backend while freezing the visual encoder and
projector. Images and positive masks undergo the same geometric augmentation;
pooled positive scores are then normalized into targets $y_{b,i}$. For
$p_{b,i}=\softmax_{i\in\mathcal V}(s_{b,i})$, the annotation loss is
$h_b=-\sum_i y_{b,i}\log p_{b,i}$. With $m_b$ indicating nonzero target mass,
the globally normalized objective at training step $k$ is
\begin{equation}
 \hardloss=\frac{\sum_bm_bh_b}{\max(1,\sum_bm_b)},\qquad
 \mathcal L=\flow+\lambda(k)\hardloss.
 \label{eq:loss}
\end{equation}
The $\pi_{0.5}$ action objective is flow matching~\cite{flowmatching,pi0}:
$\flow=\mathbb E\|v_\theta(x_\tau,\tau\mid o)-(\epsilon-\mathbf a)\|_2^2$,
where $x_\tau=(1-\tau)\mathbf a+\tau\epsilon$, $\mathbf a$ is the demonstrated
action chunk, $\epsilon\sim\mathcal N(0,I)$ is noise, and $o$ denotes policy
conditioning. Semantic guidance is active
in the first half of training; subsequent updates refine compression through
action prediction alone. The Aggregator has
no direct annotation loss, although Selector supervision updates their shared
features; action gradients propagate through the prefix to both branches.

\section{Experiments}
\label{sec:experiments}
We evaluate FocalRoute with $\pi_{0.5}$ on LIBERO and LIBERO-Plus, and conduct
real-world experiments using $\pi_{0.5}$ on the AgileX NERO robotic-arm
platform and GR00T N1.6 on the AGIBOT A3 Ultra humanoid robot. End-to-end
inference latency of $\pi_{0.5}$ and its FocalRoute variants is measured on
an NVIDIA RTX 4090 GPU and an NVIDIA Jetson AGX Orin. We additionally report
ablation studies and cross-view routing visualizations.

\begin{table*}[!t]
\centering
\caption{\textbf{Control performance and latency on LIBERO.}
At matched visual-token budgets, FocalRoute improves success over VLA-ACL,
particularly on Long, while reducing latency. Latency covers full-policy
inference on RTX 4090. Budgets sum both views; $K$ is VLA-ACL's per-view
quota. Bold marks the best non-baseline values, including ties.}
\label{tab:main-control}
\small
\begin{tabular}{lcrrrrrr}
\toprule
\multirow{2}{*}{Method} & \multirow{2}{*}{\tablehead{Visual tokens\\(Sel. + Agg.)}} & \multicolumn{5}{c}{Success Rate (\%) $\uparrow$} & \multirow{2}{*}{\tablehead{Latency (ms) $\downarrow$\\(Speedup $\uparrow$)}} \\
\cmidrule(lr){3-7}
 & & Spatial & Object & Goal & Long & Avg. & \\
\midrule
$\pi_{0.5}$ & 512 & 98.20 & 98.80 & 98.00 & 93.00 & 97.00 & 27.39 (1.00$\times$) \\
\quad + VLA-Cache & -- & 94.80 & 96.00 & 96.40 & 88.20 & 93.85 & 27.35 (1.00$\times$) \\
\quad + VLA-Pruner & -- & 95.80 & 97.20 & 95.60 & 88.00 & 94.15 & 25.10 (1.09$\times$) \\
\quad + SAFE-Pruner & -- & 97.0 & \textbf{98.8} & 96.0 & 90.2 & 95.5 & 25.85 (1.06$\times$) \\
\quad + VLA-ACL(K32) & 64 (64 + 0) & 95.60 & 97.00 & 95.80 & 85.20 & 93.40 & 16.52 (1.66$\times$) \\
\quad + VLA-ACL(K64) & 128 (128 + 0) & 97.60 & 98.60 & \textbf{98.00} & 92.00 & 96.55 & 17.25 (1.59$\times$) \\
\midrule
\rowcolor{focalgreen} \quad + \ourmethod & 64 (32 + 32) & \textbf{98.80} & 96.60 & 95.80 & 91.20 & 95.60 & \textbf{15.57} (\textbf{1.76}$\times$) \\
\rowcolor{focalgreen} \quad + \ourmethod & 128 (96 + 32) & 98.20 & \textbf{98.80} & 97.80 & \textbf{93.40} & \textbf{97.05} & 16.76 (1.63$\times$) \\
\bottomrule
\end{tabular}

\end{table*}

\begin{table*}[!t]
\centering
\caption{\textbf{Robustness on LIBERO-Plus.}
At 128 tokens, FocalRoute exceeds VLA-ACL on average, gaining in Camera and
Noise but trailing in the other categories. Avg. pools 10,030 perturbed
cases. FocalRoute and both VLA-ACL configurations use five denoising steps.
The original $\pi_{0.5}$ is a reference; VLA-ACL is reproduced locally.
Bold marks non-baseline best values.}
\label{tab:plus}
\small
\begin{tabular}{cccccccccc}
\toprule
\multirow{2}{*}{Method} & \multirow{2}{*}{\tablehead{Visual tokens\\(Sel. + Agg.)}} & \multicolumn{8}{c}{Success Rate (\%) $\uparrow$} \\
\cmidrule(lr){3-10}
 & & Camera & Robot & Language & Light & Background & Noise & Layout & Avg. \\
\midrule
$\pi_{0.5}$ & 512 & 71.04 & 74.77 & 85.82 & 95.80 & 94.89 & 86.51 & 85.84 & 83.98 \\
\quad + VLA-ACL(K64) & 128 (128 + 0) & 65.98 & \textbf{72.32} & \textbf{85.62} & \textbf{95.10} & \textbf{94.89} & 82.01 & \textbf{84.85} & 81.81 \\
\quad + VLA-ACL(K32) & 64 (64 + 0) & 59.79 & 62.65 & 82.76 & \textbf{95.10} & 89.03 & 74.08 & 80.00 & 76.26 \\
\midrule
\rowcolor{focalgreen} \quad + \ourmethod & 128 (96 + 32) & \textbf{73.17} & 69.87 & 84.06 & 91.86 & 93.31 & \textbf{87.20} & 81.51 & \textbf{82.12} \\
\rowcolor{focalgreen} \quad + \ourmethod & 64 (32 + 32) & 69.29 & 66.39 & 81.07 & 87.65 & 90.33 & 83.76 & 78.16 & 78.65 \\
\bottomrule
\end{tabular}

\end{table*}

\subsection{Experimental setup}
\paragraph{Benchmarks and evaluation.}
LIBERO~\cite{libero} covers spatial, object, goal, and long-horizon
generalization through four suites of ten tasks each. We evaluate 50 initial
states per task, giving 2,000 episodes per policy. Local main-table results
use five denoising steps and report success averaged over all episodes.
LIBERO-Plus~\cite{liberoplus} evaluates the same trained weights on 10,030
perturbed cases without fine-tuning, covering viewpoints, robot states,
instructions, lighting, backgrounds, noise, and object layouts.
Inference speedups are measured relative to the dense policy on each device.

\paragraph{Models and adaptation.}
Training uses eight NVIDIA A100 GPUs, and LIBERO and LIBERO-Plus
success-rate evaluations also run on A100 GPUs. Inference latency is
measured separately on RTX 4090 and Jetson AGX Orin.
The dense $\pi_{0.5}$ policy produces 512 visual tokens from two camera views.
Our calibrated configuration retains 128 visual tokens (96 selected + 32
aggregated); a 64-token configuration (32 + 32) explores stronger compression.
We fine-tune the router and full language/action backend for 30k updates,
preserving source token positions and freezing the visual encoder and
projector. All annotation-based configurations use Qwen3-VL-8B and
SAM ViT-H, with sparse semantic supervision during the first half of
training. Optimization and rollout
details are provided in the supplement.

\paragraph{Comparisons.}
We evaluate dense $\pi_{0.5}$ locally and reproduce VLA-ACL~\cite{vlaacl}
at matched 64/128-token budgets, measuring success rates and full-policy
latencies. In our VLA-ACL reproduction, we train the scorer with a frozen
policy and fixed per-view quotas; for FocalRoute, we jointly adapt the router
and policy backend with a shared cross-view budget. For
VLA-Cache~\cite{vlacache}, VLA-Pruner~\cite{vlapruner}, and SAFE-Pruner,
we use the LIBERO success rates reported in Table~1 of
SAFE-Pruner~\cite{safepruner} and measure full-policy latencies locally.

\subsection{Simulation evaluations}
\paragraph{Performance on LIBERO.}
FocalRoute retains dense-policy performance while removing 75\% of the
visual tokens: the 128-token model achieves 97.05\% success, compared with
97.00\% for dense $\pi_{0.5}$ (Table~\ref{tab:main-control}). Performance is
also consistent across suites: Spatial and Object match the baseline,
while Goal and Long differ by $-0.20$ and $+0.40$ percentage points.
The main benefit is therefore a shorter visual representation with
preserved control quality, rather than the small aggregate gain over the
dense policy. Together with its $1.63\times$ inference speedup, this
result supports the default 128-token budget as a favorable operating point.

\paragraph{Stronger compression and equal-budget comparisons.}
Reducing the budget to 64 tokens removes 87.5\% of the dense visual sequence
and retains 95.60\% success, at the lowest latency in Table~\ref{tab:main-control}.
FocalRoute exceeds VLA-ACL by 0.50 and 2.20 percentage points at 128 and 64
tokens, respectively, while also yielding lower measured latency at each
budget. The difference is most pronounced on Long: 93.40\% versus 92.00\%
at 128 tokens, and 91.20\% versus 85.20\% at 64 tokens. The larger gap under
strong compression suggests that the complete FocalRoute recipe better
preserves information needed for extended action sequences. These
equal-budget results compare the full methods; the contributions of
supervision and aggregation are examined in Sec.~\ref{sec:ablation}.

\paragraph{Robustness on LIBERO-Plus.}
\label{sec:plus-evaluation}
The 128-token model achieves \PlusROneTwentyEightScore\% success, within
1.86 percentage points of the original $\pi_{0.5}$ reference despite using only one
quarter of its visual tokens (Table~\ref{tab:plus}). It also exceeds
the equal-budget VLA-ACL result of \PlusVLAACLScore\%.
This aggregate comparison conceals complementary strengths: FocalRoute
performs particularly well under camera perturbations (73.17\% versus
65.98\%) and sensor noise (87.20\% versus 82.01\%), gains of 7.19 and 5.19
points over VLA-ACL. Both categories also exceed the original $\pi_{0.5}$ reference.
The result is consistent with a representation that remains useful when
visual evidence changes, although VLA-ACL leads in the other five categories.

\paragraph{Compression exposes a robustness trade-off.}
The 64-token model reaches \PlusRSixtyFourScore\%, compared with
\PlusVLAACLKThirtyTwoScore\% for VLA-ACL K32 at the same token budget and
five denoising steps (Table~\ref{tab:plus}).
Within FocalRoute, increasing the budget from 64 to 128 improves success
in all seven categories and by 3.47 points overall, versus a 1.45-point
gain on standard LIBERO. Thus the larger budget offers more protection
against distribution shift, while the smaller budget favors latency.
Viewpoint and robot-state perturbations remain the most challenging
categories for both FocalRoute configurations.

\begin{table*}[!t]
\centering
\caption{\textbf{Lower inference cost at preserved average success on AgileX NERO.}
FocalRoute retains 72.67\% average success with 75\% fewer visual tokens and
30\% lower server-side latency under continuous requests.
Avg. is the arithmetic mean of task success rates (\%).}
\label{tab:nero}
\small
\setlength{\tabcolsep}{4pt}
\begin{tabular}{lcrrrrr}
\toprule
\multirow{2}{*}{Method} & \multirow{2}{*}{\tablehead{Visual tokens\\(Sel. + Agg.)}} & \multicolumn{4}{c}{Success Rate (\%) $\uparrow$} & \multirow{2}{*}{\tablehead{Latency (ms) $\downarrow$\\(Speedup $\uparrow$)}} \\
\cmidrule(lr){3-6}
 & & Cup\_placement & Plush\_placement & Object\_sorting & Avg. & \\
\midrule
$\pi_{0.5}$ & 768 & 84.00 & 54.00 & 80.00 & 72.67 & 39.20 (1.00$\times$) \\
\midrule
\rowcolor{focalgreen} \textbf{+ FocalRoute} & 192 (128 + 64) & 88.00 & 52.00 & 78.00 & 72.67 & 27.44 (1.43$\times$) \\
\bottomrule
\end{tabular}

\par\vspace{7pt}
\includegraphics[width=\textwidth]{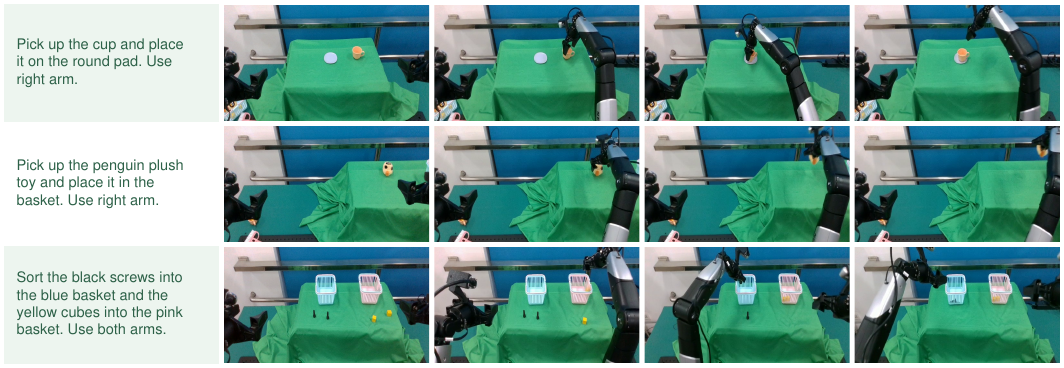}
\captionof{figure}{\textbf{NERO tasks span rigid, deformable, and multi-object manipulation.}
The sequences illustrate distinct grasping and placement demands,
with each dataset instruction paired with four chronological frames.}
\label{fig:nero}
\end{table*}

\subsection{Real-world evaluations}
\paragraph{Multi-view manipulation with robotic arms.}
On AgileX NERO, we evaluate $\pi_{0.5}$ on cup placement, plush placement,
and object sorting (Fig.~\ref{fig:nero}), using a third-person camera and
two wrist cameras. FocalRoute matches the dense policy's 72.67\%
average success rate using one quarter of its visual tokens
(Table~\ref{tab:nero}). Cup placement improves by four percentage points,
while plush placement and object sorting each decline by two.
Server-side latency falls from 39.20 to 27.44\,ms under continuous requests,
a 30\% reduction ($1.43\times$ speedup). These results extend the
accuracy--efficiency trade-off to three-view physical manipulation,
preserving average success at lower inference cost despite task-specific
differences.

\begin{samepage}
\begin{nolinenumbers}
\par\addvspace{\baselineskip}
\noindent\begin{minipage}{\columnwidth}
\centering
\captionof{table}{\textbf{Compact visual input supports self-charging.}
On AGIBOT A3 Ultra, FocalRoute reduces GR00T N1.6 visual tokens by 80\%
while success increases from 80\% to 86\%.}
\label{tab:a3-charging}
\small
\setlength{\tabcolsep}{2pt}
\begin{tabular}{lcc}
\toprule
\multirow{2}{*}{Method} & \multirow{2}{*}{\tablehead{Visual tokens\\(Sel. + Agg.)}} & Success Rate (\%) $\uparrow$ \\
\cmidrule(lr){3-3}
 & & Self-charging \\
\midrule
GR00T N1.6 & 320 & 80.00 \\
\midrule
\rowcolor{focalgreen} \textbf{+ FocalRoute} & 64 (32 + 32) & 86.00 \\
\bottomrule
\end{tabular}

\par
\end{minipage}
\par
\end{nolinenumbers}

\paragraph{Humanoid self-charging.}
On the AGIBOT A3 Ultra humanoid robot, GR00T N1.6 controls insertion of a
charging plug into the robot's own port. FocalRoute reduces its visual input
from 320 to 64 tokens (32 selected + 32 aggregated), an 80\% reduction,
while success rises from 80\% to 86\% (Table~\ref{tab:a3-charging}).
Together with NERO, this result supports visual compression across two
policy backbones and robot embodiments, from tabletop manipulation to
body-relative interaction.
\end{samepage}

\medskip
\begin{samepage}
\subsection{Ablation studies}
\label{sec:ablation}
\begin{nolinenumbers}
\par\addvspace{\baselineskip}
\noindent\begin{minipage}{\columnwidth}
\centering
\captionof{table}{\textbf{LIBERO ablations of semantic supervision and token aggregation.}
FocalRoute variants use 128 visual tokens and five denoising steps.
Bold marks the best non-baseline success rates.}
\label{tab:r128-ablation}
\small
\setlength{\tabcolsep}{1.5pt}
\begin{tabular}{lcrrrrr}
\toprule
\multirow{2}{*}{Variant} & \multirow{2}{*}{\tablehead{Visual tokens\\(Sel. + Agg.)}} & \multicolumn{5}{c}{Success Rate (\%) $\uparrow$} \\
\cmidrule(lr){3-7}
 & & Spatial & Object & Goal & Long & Avg. \\
\midrule
$\pi_{0.5}$ & 512 & 98.20 & 98.80 & 98.00 & 93.00 & 97.00 \\
\midrule
w/o annotation & 128 (96 + 32) & 97.60 & 98.60 & 97.20 & 91.80 & 96.30 \\
w/o Aggregator & 128 (128 + 0) & \textbf{98.60} & 97.40 & 97.00 & 93.00 & 96.50 \\
\midrule
\rowcolor{focalgreen} \textbf{FocalRoute} & 128 (96 + 32) & 98.20 & \textbf{98.80} & \textbf{97.80} & \textbf{93.40} & \textbf{97.05} \\
\bottomrule
\end{tabular}

\end{minipage}
\par
\end{nolinenumbers}
\end{samepage}

\paragraph{Component contributions.}
At 128 tokens (Table~\ref{tab:r128-ablation}), FocalRoute achieves 97.05\%,
compared with 96.30\% for w/o annotation and 96.50\% for w/o Aggregator.
It leads the former in all four suites, especially Long (+1.60 points), and
the latter in three, especially Object (+1.40 points). The 0.75/0.55-point
average gains support the combined recipe: semantic guidance prioritizes
task-relevant detail, while aggregation retains a path to broader context.

\begin{nolinenumbers}
\par\addvspace{\baselineskip}
\noindent\begin{minipage}{\columnwidth}
\centering
\captionof{table}{\textbf{Cross-view allocation on LIBERO.}
Fixed (16/view) uses semantic supervision and selects exactly 16 tokens
from each view. Both variants use 64 (32 + 32) tokens and five denoising
steps. Bold marks the best success rates.}
\label{tab:r64-view-ablation}
\small
\setlength{\tabcolsep}{1.5pt}
\begin{tabular}{lcrrrrr}
\toprule
\multirow{2}{*}{Allocation} & \multirow{2}{*}{\tablehead{Visual tokens\\(Sel. + Agg.)}} & \multicolumn{5}{c}{Success Rate (\%) $\uparrow$} \\
\cmidrule(lr){3-7}
 & & Spatial & Object & Goal & Long & Avg. \\
\midrule
Fixed (16/view) & 64 (32 + 32) & 96.80 & \textbf{97.20} & \textbf{96.20} & 89.60 & 94.95 \\
\midrule
\rowcolor{focalgreen} \textbf{FocalRoute} & 64 (32 + 32) & \textbf{98.80} & 96.60 & 95.80 & \textbf{91.20} & \textbf{95.60} \\
\bottomrule
\end{tabular}

\end{minipage}
\par
\end{nolinenumbers}

\paragraph{Cross-view allocation.}
At 64 tokens (Table~\ref{tab:r64-view-ablation}), joint selection reaches
95.60\% versus 94.95\% with fixed quotas. Spatial and Long gains of 2.00 and
1.60 points outweigh Object and Goal decreases of 0.60 and 0.40 points.
Unlike fixed quotas, joint selection can transfer capacity to the view
containing more task-relevant evidence without increasing the total budget.
This flexibility is consistent with the stronger spatial and long-horizon
performance under the matched training budget.

\medskip
\begin{samepage}
\subsection{Inference efficiency}
\begin{nolinenumbers}
\par\addvspace{\baselineskip}
\noindent\begin{minipage}{\columnwidth}
\centering
\captionof{table}{\textbf{LLM savings outweigh Router overhead on both GPUs.}
Module-wise and end-to-end latencies (ms) are measured with five denoising steps.
ViT includes image projection. Speedups are relative to the original $\pi_{0.5}$ on each device.
Bold: best latency and speedup values per device, excluding ViT.}
\label{tab:inference-b1}
\small
\setlength{\tabcolsep}{2pt}
\begin{tabular}{@{}lcccccc@{}}
\toprule
 & \multicolumn{3}{c}{\textbf{RTX 4090}} & \multicolumn{3}{c}{\textbf{Jetson AGX Orin}} \\
\cmidrule(lr){2-4}\cmidrule(lr){5-7}
Model & $\pi_{0.5}$ & \multicolumn{2}{c}{\textbf{+ FocalRoute}} & $\pi_{0.5}$ & \multicolumn{2}{c}{\textbf{+ FocalRoute}} \\
Visual tokens & 512 & 128 & 64 & 512 & 128 & 64 \\
\midrule
ViT (ms) & 4.91 & 4.91 & 4.91 & 26.20 & 26.20 & 26.20 \\
Router (ms) & -- & 0.18 & \textbf{0.16} & -- & 0.81 & \textbf{0.70} \\
LLM (ms) & 16.25 & 5.52 & \textbf{4.94} & 97.87 & 31.03 & \textbf{27.89} \\
Action Expert (ms) & 6.20 & 5.98 & \textbf{5.36} & 28.17 & 24.90 & \textbf{24.34} \\
\midrule
Latency (ms) $\downarrow$ & 27.39 & 16.76 & \textbf{15.57} & 153.27 & 84.34 & \textbf{77.57} \\
Speedup $\uparrow$ & 1.00$\times$ & 1.63$\times$ & \textbf{1.76}$\times$ & 1.00$\times$ & 1.82$\times$ & \textbf{1.98}$\times$ \\
\bottomrule
\end{tabular}

\end{minipage}
\par
\end{nolinenumbers}
\par\addvspace{0.5\baselineskip}
Table~\ref{tab:inference-b1} reports module-wise inference times for the
original $\pi_{0.5}$ and its 128/64-token FocalRoute variants on RTX 4090
and Jetson AGX Orin. It separates ViT (with projection), Router, LLM prefix
processing, and five-step Action Expert denoising, alongside measured
end-to-end latency and speedup relative to the original policy on each device.
\end{samepage}

\paragraph{Lower latency on both hardware platforms.}
On RTX 4090, the 128-token model reduces latency from
\InferenceDenseLatency\,ms to \InferenceROneTwentyEightLatency\,ms
($\InferenceROneTwentyEightSpeedup\times$), while preserving the dense
policy's LIBERO success rate. The 64-token model reaches
\InferenceRSixtyFourLatency\,ms ($\InferenceRSixtyFourSpeedup\times$), trading
1.45 points of success for a further 1.19\,ms reduction.
The gain is larger on Jetson AGX Orin: latency falls from 153.27\,ms to
84.34\,ms at 128 tokens and 77.57\,ms at 64 tokens, corresponding to
$1.82\times$ and $1.98\times$ speedups. Thus the benefit persists on an
embedded platform, where the 64-token model nearly halves policy latency.

\paragraph{Savings are concentrated in the language backbone.}
At 128 tokens, LLM latency decreases by 66.0\% on RTX 4090 and 68.3\% on
Orin; the 64-token configuration extends these reductions to 69.6\% and
71.5\%. The Router adds only 0.16--0.18\,ms and 0.70--0.81\,ms, respectively.
Because compression occurs after visual encoding, ViT cost is unchanged.
FocalRoute shortens the LLM's visual input without reducing image resolution
or the number of action-denoising steps. The remaining vision and action
computation limits the overall speedup and explains the diminishing latency
return from halving the compressed budget again. Latency covers policy
inference rather than the complete robot loop; separately measured stages
are not summed to reconstruct it.

\subsection{Qualitative routing analysis}
Figure~\ref{fig:routing} illustrates a changing allocation of visual detail
under a fixed total budget. In the recorded A3 Ultra self-charging sequence,
the Selector initially assigns more tokens to the chest view, reaches an
almost chest-only allocation in the middle, and shifts toward a more even
split later. Chest and right-armpit selections span 12--32 and 0--20 tokens,
respectively, while their sum remains 32. This behavior contrasts with a
fixed per-camera quota and shows that the shared budget responds to the
current observation.

Aggregation exhibits a different pattern: the source-weight mass remains
close to equally divided between the two cameras even when selected-token
counts are highly asymmetric. The capture therefore illustrates selective
detail allocation alongside broad cross-view aggregation. These weights
describe input contributions to aggregated tokens, not LLM attention or
object-specific slot semantics. The visualization comes from a recorded
demonstration; closed-loop task performance is evaluated separately in
Table~\ref{tab:a3-charging}.

\section{Conclusion}
FocalRoute combines semantically guided cross-view selection with
instruction-conditioned aggregation.

With 128/64 tokens, it achieves 97.05\%/95.60\% on LIBERO and
$1.63\times$/$1.76\times$ speedups on RTX 4090
($1.82\times$/$1.98\times$ on Jetson AGX Orin). Robotic-arm tasks retain
average success with 30\% lower latency, while humanoid self-charging
improves from 80\% to 86\% success with 80\% fewer visual tokens.

These results highlight a complementary design: semantic guidance
prioritizes relevant detail, shared cross-view selection follows changing
visual demands, and aggregation retains access to broader context.
Their combination aligns visual compression with the information needs
of robot control, supporting efficient VLA deployment.

{\small
\setlength{\bibsep}{0pt}
\bibliographystyle{ieeenat_fullname_cited}
\bibliography{references}
}
\clearpage
\onecolumn
\appendix
\setcounter{table}{0}
\setcounter{figure}{0}
\setcounter{equation}{0}
\renewcommand{\thetable}{S\arabic{table}}
\renewcommand{\thefigure}{S\arabic{figure}}
\renewcommand{\theequation}{S\arabic{equation}}
\renewcommand{\theHtable}{S\arabic{table}}
\renewcommand{\theHfigure}{S\arabic{figure}}
\renewcommand{\theHequation}{S\arabic{equation}}
\begin{center}
{\Large\bf Supplementary Material\par}
\vspace{1.0em}
\end{center}
\section{Semantic annotation and budget determination}
\label{sec:supp-annotation}

\subsection{Sampling, grounding, and segmentation}
We sample every eighth frame ($0,8,16,\ldots$) of each LIBERO episode,
yielding 34,918 two-view observations. For each view, we provide Qwen3-VL-8B
with the image and original task instruction to localize all four roles,
without a predefined object inventory. Gripper and arm annotations cover
palms and fingers, and links and joints, respectively.

We clip predicted boxes to image boundaries and use them to prompt SAM
ViT-H, with a segmentation quality threshold of 0.55 and no Gaussian context
expansion. For each role, we combine instance masks using their confidence
weights. Missing, degenerate, or unresolvable regions provide no positive supervision.

\subsection{Selection and aggregation budgets}
We align masks with the policy inputs through nearest-neighbor resizing and
padding. Each $224\times224$ input corresponds to a $16\times16$ token grid
with $14\times14$ pixels per token, giving 512 valid tokens across two views.
We compute role-normalized annotation scores with weights
$(w_{\mathrm{object}},w_{\mathrm{goal}},w_{\mathrm{gripper}},w_{\mathrm{arm}})
=(1.0,0.6,0.8,0.0)$. Eligible tokens have at least 25\% of their area covered
by the union of object, goal, and gripper masks.

We calibrate $\Nsel$ using untruncated annotation scores and equal observation
weights (Table~\ref{tab:supp-calibration}). The denominator excludes pure-arm
positions but includes boundary score mass below the coverage threshold.
The smallest budget satisfying 90\% mean retention and 32-token alignment
is $\Nsel=96$; 80 tokens fail the alignment criterion. At 96 tokens, 82.24\%
of nonempty observations individually achieve 90\% retention.

\begin{table}[htbp]
\centering
\caption{\textbf{Selection-budget calibration over 34,221 nonempty observations.}
The retained score at the chosen budget is shown in bold.}
\label{tab:supp-calibration}
\small
\begin{tabular}{lrrrrr}
\toprule
Selected tokens & 32 & 64 & 80 & 96 & 128 \\
\midrule
Mean retained score (\%) & 72.72 & 87.90 & 91.30 & \textbf{93.09} & 94.35 \\
\bottomrule
\end{tabular}
\end{table}

Following the main paper's input-size rule, we allocate one aggregation slot
per 16 valid input tokens, rounded up to a multiple of 32. Thus $\Nagg=32$
for 512 inputs, yielding a total budget of $96+32=128$ tokens. The smaller-budget
configuration uses $\Nsel=32$ and $\Nagg=32$, totaling 64 tokens.
At inference, the Selector ranks all valid positions by learned,
instruction-conditioned scores and selects the top-$\Nsel$ across views.
The Aggregator forms $\Nagg$ weighted combinations of all valid tokens,
including selected ones.

\clearpage
\section{Training and evaluation settings}
\label{sec:supp-training}

\subsection{Policy adaptation and optimization}
We use the optimization and rollout settings in Table~\ref{tab:supp-settings},
jointly training the action and time projections with the policy backend.

\begin{table}[htbp]
\centering
\caption{\textbf{Training and rollout settings shared by both FocalRoute budgets.}}
\label{tab:supp-settings}
\small
\begin{tabular}{ll}
\toprule
Setting & Value \\
\midrule
Training frames / demonstrations & 273,465 / 1,693 \\
Training updates / global batch size / per-device batch size & 30,000 / 256 / 32 \\
Training precision & bfloat16 \\
Optimizer & AdamW \\
$\beta_1$, $\beta_2$, $\epsilon$ & 0.9, 0.95, $10^{-8}$ \\
Weight decay / gradient-norm clipping threshold & $10^{-10}$ / 1.0 \\
Learning-rate warmup & 10,000 updates to $5\times10^{-5}$ \\
Learning rate after warmup & $5\times10^{-5}$ \\
Semantic loss coefficient $\lambda(k)$ & 0.01 for $k<15,000$; 0 thereafter \\
Input views / resolution / valid visual tokens & Two / $224\times224$ / 512 \\
Action chunk length / actions executed before replanning & 10 / 5 \\
Denoising solver / steps & Euler / 5 \\
Evaluation seed / official initial states & 7 / indices 0--49 per task \\
Control frequency / initial waiting steps & 20 Hz / 10 \\
Maximum episode steps: Spatial / Object / Goal / Long & 220 / 280 / 300 / 520 \\
\bottomrule
\end{tabular}
\end{table}

We set $\lambda(k)=0$ throughout the no-annotation ablation and remove the
assignment head in the selector-only ablation.

\subsection{Global normalization of sparse supervision}
Let $S_r$ denote the summed semantic loss over labeled frames on rank $r$
and $M$ the number of nonempty targets across the $W$ ranks. We use
\begin{equation}
 \widehat L_r=\frac{W S_r}{\max(M,1)}.
 \label{eq:supp-ddp}
\end{equation}
This accounts for gradient averaging with unequal label counts. We omit
semantic loss when $M=0$ and report the global mean. Unsupported valid
tokens remain in the softmax denominator, without separate binary background
supervision.

\subsection{Closed-loop evaluation}
We determine success from the simulator's task-success signal within the
episode limits in Table~\ref{tab:supp-settings}, excluding initial waiting
steps. Runtime failures are recorded separately from completed success or
timeout outcomes. We use robosuite 1.4.1 with MuJoCo 3.2.3 and rotate images
by 180 degrees before policy preprocessing. For LIBERO-Plus, we preserve
each case's prescribed initialization and instruction, including language perturbations.

We benchmark the NVIDIA Jetson AGX Orin in MAXN power mode with clocks locked.
For the NVIDIA RTX 4090, we use the default operating mode.

\clearpage
\section{LIBERO-Plus perturbation breakdown}
\label{sec:supp-plus}
We further disaggregate the main-paper results by suite and perturbation
category in Table~\ref{tab:supp-plus-suite-perturbations}.

\begin{table}[!ht]
\centering
\caption{\textbf{LIBERO-Plus success rates (\%) by suite and perturbation.}
Cases gives the shared denominator for all four configurations. We report
case-weighted averages over each suite's seven perturbation categories and
over all 10,030 cases, using the same evaluations as the main paper.}
\label{tab:supp-plus-suite-perturbations}
\small
\begin{tabular}{lrrrrr}
\toprule
Perturbation & Cases & \shortstack{VLA-ACL\\128 tokens} & \shortstack{VLA-ACL\\64 tokens} & \shortstack{FocalRoute\\128 tokens} & \shortstack{FocalRoute\\64 tokens} \\
\midrule
\multicolumn{6}{l}{\textbf{Spatial}} \\
Camera Viewpoints & 376 & 67.82 & 64.10 & 74.47 & 66.49 \\
Robot Initial States & 350 & 75.14 & 70.00 & 73.71 & 67.14 \\
Language Instructions & 390 & 90.26 & 87.18 & 90.00 & 88.72 \\
Light Conditions & 292 & 97.95 & 97.26 & 84.93 & 84.93 \\
Background Textures & 258 & 97.29 & 94.19 & 95.35 & 95.35 \\
Sensor Noise & 351 & 86.89 & 78.92 & 93.73 & 90.03 \\
Objects Layout & 385 & 96.88 & 90.39 & 91.69 & 88.31 \\
\addlinespace[2pt]
\textbf{Spatial Avg.} & 2,402 & \textbf{86.80} & \textbf{82.35} & \textbf{85.97} & \textbf{82.47} \\
\midrule
\multicolumn{6}{l}{\textbf{Object}} \\
Camera Viewpoints & 396 & 80.30 & 70.96 & 92.93 & 88.38 \\
Robot Initial States & 398 & 69.35 & 55.28 & 70.60 & 64.57 \\
Language Instructions & 354 & 88.70 & 87.85 & 90.68 & 88.14 \\
Light Conditions & 297 & 97.31 & 97.64 & 98.99 & 90.24 \\
Background Textures & 248 & 99.19 & 93.95 & 97.58 & 96.37 \\
Sensor Noise & 422 & 92.89 & 86.02 & 96.45 & 94.55 \\
Objects Layout & 403 & 88.09 & 85.36 & 85.86 & 84.37 \\
\addlinespace[2pt]
\textbf{Object Avg.} & 2,518 & \textbf{86.97} & \textbf{81.10} & \textbf{89.71} & \textbf{85.98} \\
\midrule
\multicolumn{6}{l}{\textbf{Goal}} \\
Camera Viewpoints & 408 & 67.16 & 60.29 & 70.59 & 68.14 \\
Robot Initial States & 409 & 69.44 & 61.86 & 68.70 & 69.93 \\
Language Instructions & 410 & 71.46 & 69.76 & 69.02 & 66.83 \\
Light Conditions & 279 & 89.61 & 93.55 & 91.40 & 89.25 \\
Background Textures & 281 & 89.68 & 83.99 & 91.46 & 88.97 \\
Sensor Noise & 379 & 80.21 & 74.41 & 79.16 & 74.93 \\
Objects Layout & 425 & 67.29 & 65.88 & 64.00 & 62.82 \\
\addlinespace[2pt]
\textbf{Goal Avg.} & 2,591 & \textbf{74.99} & \textbf{71.17} & \textbf{74.72} & \textbf{72.87} \\
\midrule
\multicolumn{6}{l}{\textbf{Long}} \\
Camera Viewpoints & 419 & 49.64 & 44.87 & 55.85 & 54.89 \\
Robot Initial States & 393 & 75.83 & 64.38 & 66.92 & 63.87 \\
Language Instructions & 383 & 93.21 & 87.47 & 87.99 & 81.98 \\
Light Conditions & 274 & 95.26 & 91.61 & 91.97 & 86.13 \\
Background Textures & 289 & 94.12 & 85.12 & 89.62 & 82.01 \\
Sensor Noise & 449 & 69.49 & 58.80 & 80.18 & 76.17 \\
Objects Layout & 312 & 89.74 & 79.49 & 87.18 & 78.53 \\
\addlinespace[2pt]
\textbf{Long Avg.} & 2,519 & \textbf{78.92} & \textbf{70.86} & \textbf{78.48} & \textbf{73.64} \\
\midrule
\textbf{Overall Avg.} & 10,030 & \textbf{81.81} & \textbf{76.26} & \textbf{82.12} & \textbf{78.65} \\
\bottomrule
\end{tabular}

\end{table}

\clearpage
\section{Token-routing visualizations}
\label{sec:supp-token-visuals}
\subsection{Three-camera selection and aggregation on NERO}
\begin{figure}[!ht]
\centering
\includegraphics[width=0.92\linewidth]{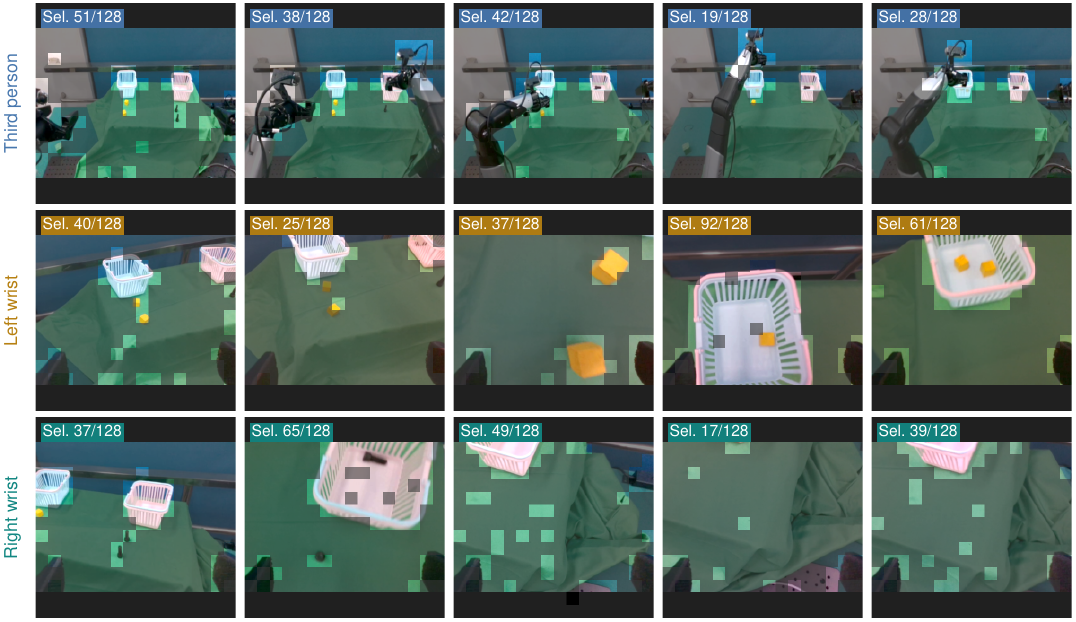}
\caption{\textbf{Three-view selection on a NERO training demonstration.}
Each column corresponds to one observation; rows show the third-person,
left-wrist, and right-wrist views. The 128 selected patches across the three
views retain their colors.}
\label{fig:supp-nero-tokens}
\end{figure}

We visualize FocalRoute token selections without state-text conditioning
on a NERO SORT demonstration (Figure~\ref{fig:supp-nero-tokens}). We perform
five-step denoising on representative observations.
For each view, we preserve the aspect ratio during resizing and pad to
$224\times224$, yielding a $16\times16$ token grid.

\begin{figure}[!ht]
\centering
\includegraphics[width=0.92\linewidth]{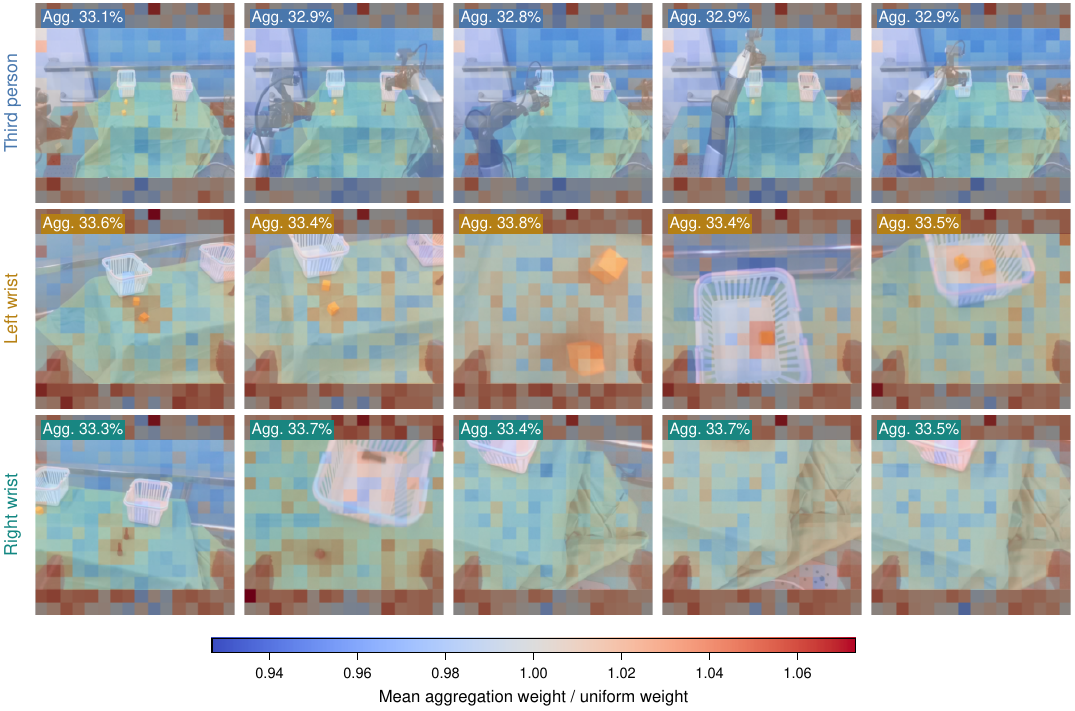}
\caption{\textbf{Aggregation-source weights on the matched NERO observations.}
Colors show source weights averaged over all 64 aggregation slots, relative
to the uniform weight $1/768$. A shared color scale applies to all panels;
a value of one equals the uniform source weight. Labels report each view's share
of the total aggregation mass. The slot-averaged weights remain close to
uniform, ranging from $0.95$ to $1.07$ times the uniform weight.
Columns and rows correspond to those in
Figure~\ref{fig:supp-nero-tokens}.}
\label{fig:supp-nero-aggregation}
\end{figure}

\clearpage
Figure~\ref{fig:supp-nero-aggregation} complements the selection results with
the source weights of the 64 aggregated tokens on the same NERO observations.

\clearpage
\subsection{Four-method comparison on matched LIBERO observations}
\begin{figure}[!ht]
\centering
\includegraphics[width=\linewidth]{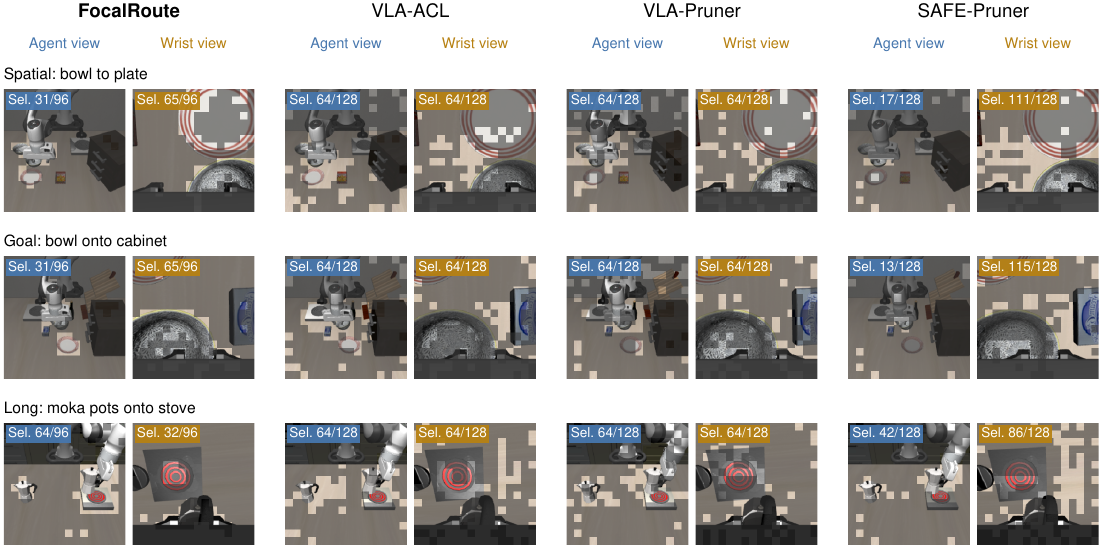}
\caption{\textbf{Four visual-token compression methods on identical LIBERO inputs.}
The method groups show FocalRoute, VLA-ACL, VLA-Pruner, and SAFE-Pruner
from left to right, each with agent and wrist views. Rows correspond to
different tasks. FocalRoute selects 96 tokens
across views and adds 32 aggregated tokens (not shown); VLA-ACL and
VLA-Pruner select 64 per view, while SAFE-Pruner selects 128 across views.
Numerical labels report per-view and total selected-token counts.}
\label{fig:supp-libero-tokens}
\end{figure}

We compare four methods on observations from FocalRoute rollouts
(Figure~\ref{fig:supp-libero-tokens}). To match the post-compression budget
of 128 tokens (25\% of 512), we use observations at which SAFE-Pruner
performs token pruning. For each rollout, we choose the last such observation
at or before the temporal midpoint. All methods receive identical images,
instructions, and states.

For our local $\pi_{0.5}$ adaptations of VLA-Pruner and SAFE-Pruner, we replay
all preceding planning observations to preserve temporal context. We use
five denoising steps, the same noise sequence, and pruning after the third
prefix layer. VLA-Pruner retains all 512 tokens for its first three planning
calls, as does SAFE-Pruner on keyframes. In this visualization, we evaluate
VLA-ACL only for token selection. These qualitative comparisons do not
measure keyframe frequency or closed-loop success rates, nor do they
reproduce the original authors' published success-rate evaluations.

\end{document}